\documentclass[letterpaper]{article}
\usepackage{aaai2027}
\usepackage[hyphens]{url}
\usepackage{graphicx}
\usepackage{natbib}
\usepackage{caption}
\usepackage{booktabs}
\usepackage{multirow} 
\usepackage{amsmath,amssymb}
\title{TIDE: Trajectory-Informed Distillation with Hierarchical Multi-Scale Alignment for Electrolyte Property Prediction}
\author{
    Shuwen Qi\equalcontrib\textsuperscript{\rm 1,\rm 2},
    Boxuan Zhang\equalcontrib\textsuperscript{\rm 1,\rm 3},
    Jiahui Shi\corresponding\textsuperscript{\rm 1,\rm 3},
    Zikang Wang\textsuperscript{\rm 1},
    Yun-Pei Liu\textsuperscript{\rm 4},\\
    Zilin Chen\textsuperscript{\rm 5},
    Haichao Huang\textsuperscript{\rm 5},
    Linjing Li\textsuperscript{\rm 1,\rm 3},
    Daniel Dajun Zeng\textsuperscript{\rm 1,\rm 3}
}
\affiliations{
    \textsuperscript{\rm 1}State Key Laboratory of Multimodal Artificial Intelligence Systems, Institute of Automation, Chinese Academy of Sciences, Beijing 100190, China\\
    \textsuperscript{\rm 2}School of Advanced Interdisciplinary Sciences, University of Chinese Academy of Sciences, Beijing 101408, China\\
    \textsuperscript{\rm 3}School of Artificial Intelligence, University of Chinese Academy of Sciences, Beijing 100049, China\\
    \textsuperscript{\rm 4}Shanghai Smart Logic Technology Co., Ltd., Shanghai 200443, China\\
    \textsuperscript{\rm 5}Tsinghua Shenzhen International Graduate School, Tsinghua University, Shenzhen 518055, China\\
    jiahui.shi@ia.ac.cn
}

\begin{document}
\nocopyright
\maketitle
\begin{abstract}
Accurate and efficient prediction of electrolyte properties is critical for accelerating electrolyte design, where candidate formulations must be screened across vast compositional spaces. Although existing learning-based methods have achieved promising results for several electrolyte properties, they remain less effective for transport-related properties, including viscosity, diffusion coefficient, and ionic conductivity. This limitation arises in part because most existing approaches rely predominantly on static formulation information and do not explicitly incorporate the microscopic dynamical processes underlying molecular and ionic transport. We propose TIDE, a trajectory-informed distillation framework that uses molecular dynamics trajectories as privileged supervision during training while requiring only static formulation inputs at inference time. This design transfers dynamic information into deployable property predictors without incurring simulation cost for new candidates. We further introduce TIDE-HMS, a hierarchical multi-scale framework that aligns atom, functional-group, molecule, and formulation-level trajectory targets with latent representations of matching granularity, reducing interference among heterogeneous dynamic signals. Through extensive experimental validation, TIDE consistently improves multiple static encoders across density, dielectric constant, viscosity, diffusion coefficient, and conductivity. TIDE-HMS achieves state-of-the-art performance, attaining a mean $R^2$ of 0.9923 and a mean MAPE of 3.12\%, with an average $R^2$ improvement of 15.9\% and a MAPE reduction of 43.6\% over the best-performing baseline. Ablations further demonstrate the generality of trajectory-informed pretraining and the complementary benefits of multi-scale supervision, while continuous temperature-concentration evaluations reveal physically consistent transport trends.
\end{abstract}

\begin{links}
    \link{Code}{https://github.com/ScienceOne-AI/S1-Electrolyte}
\end{links}

\section{Introduction}

Electrolytes directly affect ion transport, interfacial stability, and battery safety \cite{1batterysafety}. Practical electrolyte design requires screening a large space of multi-component formulations, where macroscopic properties depend jointly on solvent and salt chemistry, component ratios, salt concentration, and temperature. Although Molecular dynamics (MD) and first-principles simulations provide detailed microscopic insights, their computational cost limits their use in high-throughput screening \cite{1MD}. Accurate and efficient prediction from static formulation information is therefore essential for accelerating electrolyte development.

Existing machine learning approaches usually avoid this cost by predicting electrolyte properties from static formulation inputs \cite{1Nair2025AI,1trans}, such as molecular fingerprints, SMILES strings, molecular graphs, or static three-dimensional structures. They obtain formulation-level features by aggregating component representations according to their respective ratios. While these approaches effectively encode the compositional, topological, and local geometric information of the system, they are inherently incapable of capturing temporally dynamic evolution \cite{1RechargeableBatteries,1Interactions}, rendering them insufficient for achieving unified high-accuracy prediction of electrolyte properties that involve transport coefficients \cite{1Chew2024Viscosity}.

To bridge the gap between static formulation inputs and transport-related dynamics, we propose TIDE, a general trajectory-informed distillation framework that uses MD trajectories only during training to transfer dynamic information into a static formulation encoder. At inference time, TIDE requires only static formulation inputs and does not process MD trajectories. We further develop TIDE-HMS to account for the multi-scale nature of trajectory-derived signals: atom, functional-group, molecule, and formulation-level targets differ in physical meaning and representation granularity. Instead of supervising all targets through a single global representation, TIDE-HMS aligns each target with a latent representation of matching granularity, reducing interference among heterogeneous supervision signals.

We evaluate the proposed framework on the SL-EDB electrolyte dataset \cite{1data}. Experiments show that trajectory-informed pretraining consistently improves static formulation models built with different molecular encoders and aggregation strategies, with the largest gains on viscosity, diffusion coefficient, and conductivity. Across five electrolyte properties, TIDE-HMS achieves the best overall performance, reaching a mean $R^2$ of 0.9923 and a mean MAPE of 3.12\%. Ablations across formulation backbones confirm the generality of trajectory-informed pretraining, while leave-one-scale-out results show that the four trajectory targets provide complementary supervision, with molecule- and formulation-level dynamics contributing most strongly to transport-related properties. Additional continuous-condition analyses show that the predicted transport responses follow established physical priors.

Our main contributions are:

1. We propose TIDE, a trajectory-informed distillation framework that uses MD-derived dynamic targets as training-time supervision for trajectory-free electrolyte property prediction.

2. We introduce TIDE-HMS, which performs hierarchical multi-scale alignment between trajectory-derived targets and static representations at corresponding physical granularities.

3. We conduct formulation-system-level OOD evaluation, ablations, and continuous-condition analyses, demonstrating model generality and physical consistency, while TIDE-HMS outperforms SOTA property prediction models with an average $R^2$ improvement of 15.9\% and a MAPE reduction of 43.6\% over the best-performing baseline.

\section{Related Work}

\subsection{Electrolyte Property Prediction}
Electrolyte properties are commonly estimated using empirical relations or molecular simulations. Empirical models can lose accuracy in concentrated multicomponent mixtures, and simulations remain costly for high-throughput screening \cite{2.1Landesfeind2019}.Data-driven approaches include descriptor-based regression, learned mixture representations, and chemical foundation models. Descriptor-based methods pair molecular fingerprints or physicochemical descriptors with conventional regressors \cite{2Kumar2025}. Among mixture encoders, F-GCN weights component embeddings by molar fraction, and MolSets uses permutation-invariant aggregation \cite{2F-GCN,2molsets}. GeoMix models intermolecular interactions using equivariant three-dimensional representations and has been evaluated on conductivity datasets such as CALiSol \cite{2geomix,2deBlasio2024}. Bamboo-mixer combines pretrained molecular embeddings and invariant aggregation with temperature--concentration priors \cite{2bamboo}. SMI-TED-IC encodes molecular identities and compositions using a pretrained SMILES Transformer and incorporates temperature during fine-tuning \cite{2SMI-TED}.

These studies typically predict individual properties from static formulation inputs. Scalar property labels describe macroscopic outcomes and provide limited direct supervision for the time-dependent microscopic processes that govern transport. Trajectory-derived supervision can supply these dynamical signals when training a static encoder for joint property prediction.

\subsection{Learning from Molecular Trajectories}
MD trajectories capture atomic fluctuations, coordination changes, and molecular motion. Direct trajectory models process sequences of molecular configurations. Graph VAMPNet identifies metastable states from trajectory snapshots, and Temporal GNN combines spatial message passing with temporal modeling across frames \cite{2GraphVAMPNet,2TemporalGNN}.

In language-model reasoning, PIVOT inserts teacher corrections into student rollouts and applies token-level supervision to the corrected segments~\cite{yang2026pivot}. In molecular representation learning, ProtMD uses atom denoising and snapshot ordering to learn conformational dynamics \cite{2ProtMD}. D\&D transfers knowledge from three-dimensional denoising models to two-dimensional molecular encoders \cite{2D&D}. Prior molecular studies primarily focus on individual molecules or protein--ligand systems. Direct trajectory models also require sequential configurations for new systems, which adds simulation cost when trajectories are unavailable. TIDE uses four scale-specific trajectory descriptors during pretraining to learn static representations of multicomponent electrolytes and predicts multiple properties from static formulation inputs at inference.

\section{Method}

\begin{figure*}[t]
\centering
\includegraphics[width=0.99\textwidth]{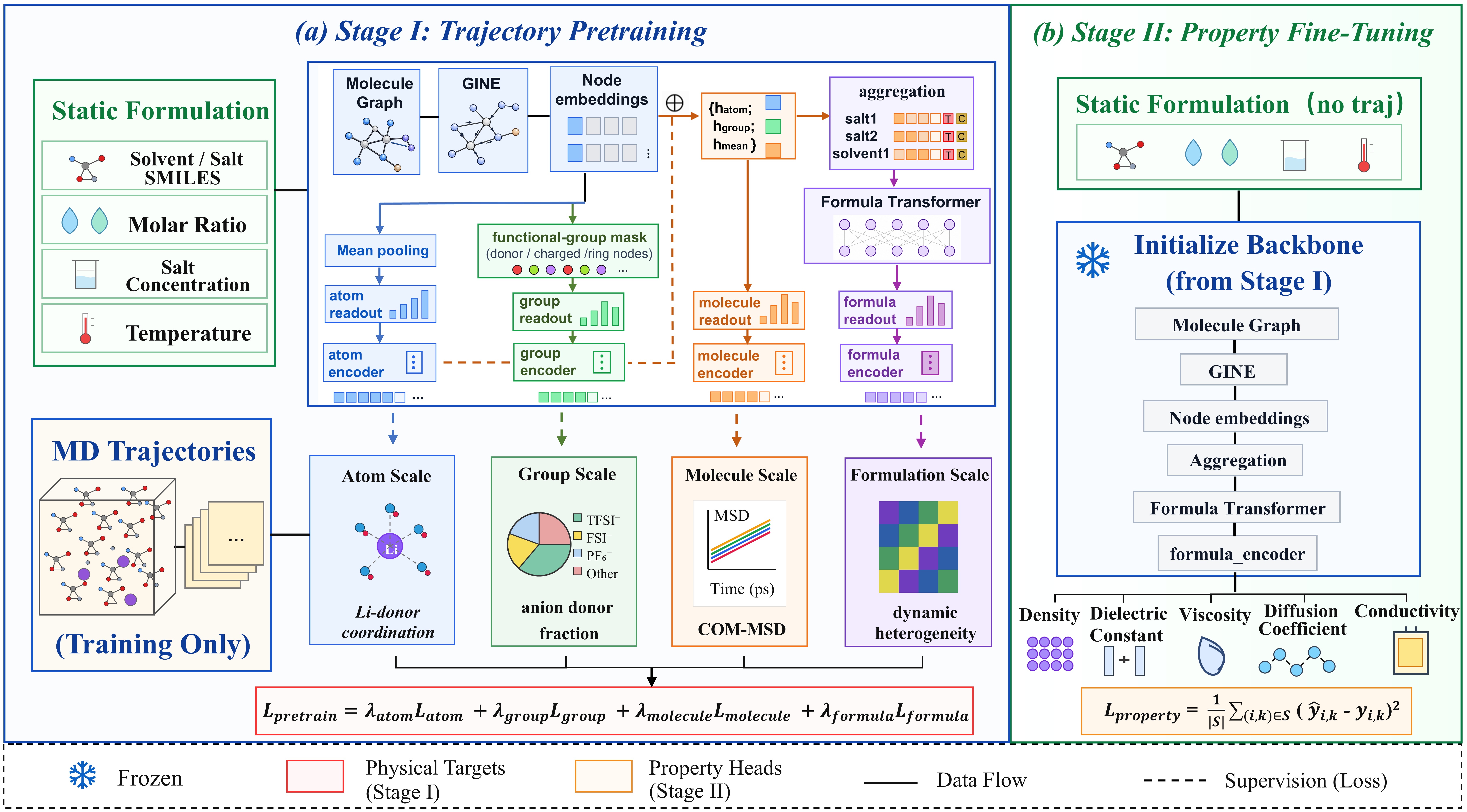}
\caption{Overview of the proposed two-stage trajectory-informed learning framework.}
\label{fig:framework}
\end{figure*}
\subsection{Task Definition}

We formulate the prediction of macroscopic electrolyte properties from static formulation-level information as a supervised representation learning task. The goal is to learn a formulation encoder that can map static composition information to representations predictive of both trajectory-derived dynamics and downstream macroscopic properties. The input for the $i$-th electrolyte case is defined as: 

\begin{equation}
x_{i} = \left\{\left(s_{i j} , r_{i j} , c_{i j}\right)_{j = 1}^{M_{i}} , T_{i} , C_{i}\right\} ,
\end{equation}

\noindent where $M_{i}$ is the number of components, $s_{i j}$ denotes the molecular structure of component $j$, $r_{i j}$ is its molar ratio, and $c_{i j}$ acts as an indicator of whether the component functions as a solvent or a salt. $T_{i}$ and $C_{i}$ represent the ambient temperature and salt concentration, respectively. The model aims to predict a macroscopic property vector:

\begin{equation}
\mathbf{y}_{i} = \left[y_{i}^{\rho} , y_{i}^{\epsilon} , y_{i}^{\eta} , y_{i}^{D} , y_{i}^{\sigma}\right] \in \mathbb{R}^{5} ,
\end{equation}

\noindent which corresponds to the density, dielectric constant, viscosity, diffusion coefficient, and conductivity of the electrolyte system.
\subsection{Framework Overview}

To bridge the gap between static formulations and microscopic dynamics, we adopt a two-stage learning framework, as illustrated in Fig.1. In Stage I, TIDE uses multi-scale trajectory-derived targets to pretrain static formulation encoders with different molecular representations and aggregation strategies. TIDE predicts all four targets from a shared formulation-level representation, whereas TIDE-HMS aligns each target with a latent representation of matching physical granularity. In Stage II, the trajectory heads are removed, and the pretrained encoder is fine-tuned for macroscopic property prediction using only static formulation inputs.

\subsection{Multi-Scale Trajectory Targets}

\begin{figure*}[t]
\centering
\includegraphics[width=0.70\textwidth]{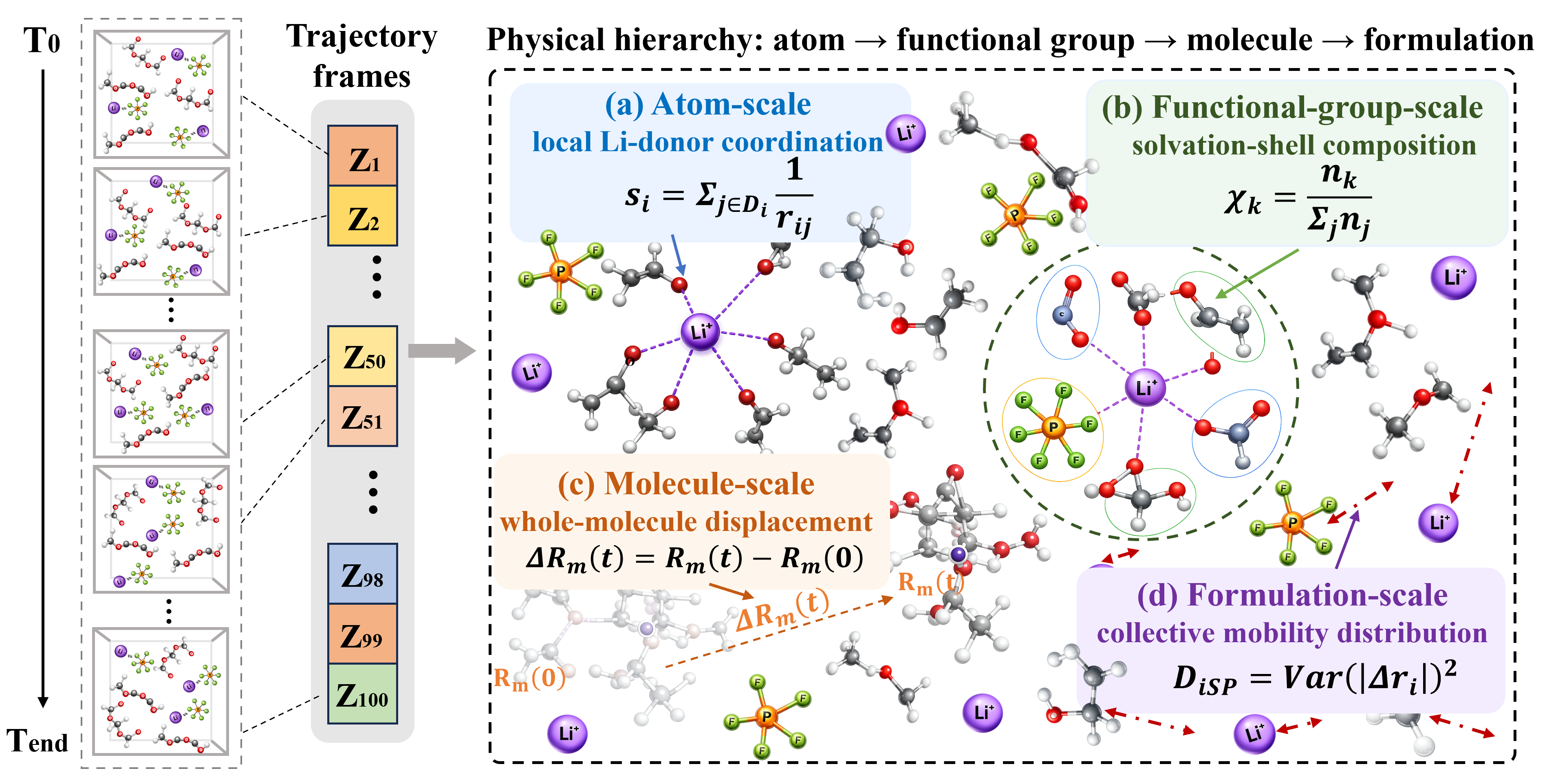}
\caption{Multi-scale trajectory targets.}
\label{fig:targets}
\end{figure*}

To distill dynamic information from MD trajectories, we uniformly sample L frames and extract four scale-specific descriptors at the atom, functional-group, molecule, and formulation levels, as illustrated in Fig.2. These literature-grounded targets capture Li–donor coordination, solvation-shell composition, molecular displacement, and dynamic heterogeneity \cite{3solvation-shellcomposition}, forming a physical hierarchy from local coordination dynamics to collective transport behavior. For scale (s), the temporally ordered target is
\begin{equation}
\mathbf{z}_{i}^{(s)}
=
\left[
q_{i,1}^{(s)},\ldots,q_{i,L}^{(s)}
\right],
\quad
s\in\{\mathrm{atom},\mathrm{group},\mathrm{mol},\mathrm{form}\},
\end{equation}
where $q_{i,t}^{(s)}$ denotes the physical quantity extracted from frame $t$ of formulation $i$.

\paragraph{Atom-level: coordination strength.}
For each Li ion, we identify the $k$ nearest donor atoms among
$\{\mathrm{O},\mathrm{N},\mathrm{F},\mathrm{S},\mathrm{Cl}\}$ and compute an inverse-distance score:
\begin{equation}
q_i^{(a)}(t)
=
\frac{1}{|\mathcal{L}_i|}
\sum_{u\in\mathcal{L}_i}
\frac{1}{k}
\sum_{v\in\mathcal{N}_k(u)}
\frac{1}{d_{uv}(t)+\varepsilon},
\end{equation}
where $\mathcal{L}_i$ denotes the set of Li ions in formulation $i$,
$\mathcal{N}_k(u)$ is the set of the $k$ nearest donor atoms to Li ion $u$,
and $d_{uv}(t)$ is their distance at frame $t$.
Larger values indicate shorter Li--donor distances and stronger local coordination \cite{3dynamicheterogeneity}.

\paragraph{Functional-group-level: coordination composition.}
Donor atoms within a fixed Li-centered cutoff are categorized according to
whether they belong to an anion or a solvent. We define
\begin{equation}
q_i^{(g)}(t)
=
\frac{1}{|\mathcal{L}_i|}
\sum_{u\in\mathcal{L}_i}
\frac{
n_{u}^{\mathrm{anion}}(t)
}{
n_{u}^{\mathrm{anion}}(t)
+
n_{u}^{\mathrm{solvent}}(t)
+
\varepsilon
},
\end{equation}
where $n_{u}^{\mathrm{anion}}(t)$ and
$n_{u}^{\mathrm{solvent}}(t)$ denote the numbers of anion-derived and
solvent-derived donor atoms, respectively, within the coordination shell of
Li ion $u$. This target tracks whether the solvation shell is solvent-rich or
anion-rich over time \cite{3Functional-group}.

\paragraph{Molecule-level: mobility.}
For molecule $m$, let $\mathbf{R}_m(t)$ denote its mass-weighted center of mass
after periodic-boundary correction. Relative to the first sampled frame
$t_0$, the molecule-level target is
\begin{equation}
q_i^{(m)}(t)
=
\frac{1}{|\mathcal{M}_i|}
\sum_{m\in\mathcal{M}_i}
\left\|
\mathbf{R}_m(t)-\mathbf{R}_m(t_0)
\right\|_2^2,
\end{equation}
where $\mathcal{M}_i$ is the set of mobile molecules in formulation $i$ \cite{3Molecule-level}.
This target summarizes molecular translational mobility and is closely related
to transport properties.

\paragraph{Formulation-level: dynamic heterogeneity.}
Let the squared displacement of molecule $m$ be
\begin{equation}
\Delta_m(t)
=
\left\|
\mathbf{R}_m(t)-\mathbf{R}_m(t_0)
\right\|_2^2.
\end{equation}
The formulation-level target is defined as
\begin{equation}
q_i^{(f)}(t)
=
\operatorname{Std}_{m\in\mathcal{M}_i}
\left[
\Delta_m(t)
\right].
\end{equation}
It distinguishes formulations with relatively uniform molecular mobility from
mixtures containing species with markedly different motions \cite{3Formulation-level}.

\subsection{TIDE-HMS}
TIDE-HMS explicitly aligns trajectory-derived supervision with the representation hierarchy of the molecular encoder. Given a static electrolyte formulation $x_i$, each component molecule is converted into a molecular graph and processed by a graph feature layer and GINE message-passing layers \cite{3GINE}. The resulting node embeddings are used to derive four scale-specific representations:
\begin{equation}
\mathcal{H}_i=
\left\{
\mathbf{h}_i^{(a)},
\mathbf{h}_i^{(g)},
\mathbf{h}_i^{(m)},
\mathbf{h}_i^{(f)}
\right\},
\end{equation}
where $a$, $g$, $m$, and $f$ denote the atom, functional-group, molecule, and formulation levels, respectively. The atom-level representation $\mathbf{h}_i^{(a)}$ is obtained by mean pooling the node embeddings within each component and aggregating the resulting states according to their molar ratios. The functional-group-level representation $\mathbf{h}_i^{(g)}$ is derived by selecting atoms associated with donor, charged, and ring environments, applying mean and max pooling to these subsets, and performing ratio-weighted aggregation across components. The molecule-level representation $\mathbf{h}_i^{(m)}$ integrates the global node summary with the corresponding atom- and functional-group-level features through a learnable readout, followed by ratio-weighted component aggregation. The formulation-level representation $\mathbf{h}_i^{(f)}$ combines each molecule state with component-type and molar-ratio embeddings, temperature, and salt concentration; the resulting component sequence is processed by a formulation transformer, followed by gated pooling and normalization.

Each scale-specific representation is connected to an independent trajectory prediction head:
\begin{equation}
\hat{\mathbf{z}}_i^{(s)}
=
g_s\!\left(\mathbf{h}_i^{(s)}\right),
\qquad
s\in\mathcal{S},
\end{equation}
where $\mathcal{S}=\{a,g,m,f\}$ and $\hat{\mathbf{z}}_i^{(s)}$ denotes the predicted trajectory sequence at scale $s$. The multi-scale pretraining objective is defined as
\begin{equation}
\mathcal{L}_{\mathrm{HMS}}
=
\sum_{s\in\mathcal{S}}
\lambda_s
\mathcal{L}_s
\left(
\hat{\mathbf{z}}_i^{(s)},
\mathbf{z}_i^{(s)}
\right),
\end{equation}
where $\mathbf{z}_i^{(s)}$ is the corresponding MD-derived trajectory target, $\mathcal{L}_s$ is the scale-specific Huber loss, and all scale weights $\lambda_s$ are set equally.
TIDE-HMS further applies scale-specific gradient routing. Atom- and functional-group-level losses update the graph encoder and their corresponding readouts. For the molecule- and formulation-level losses, we detach lower-level features so that these losses update only their matched higher-level modules. This design preserves scale correspondence and reduces interference among heterogeneous trajectory signals.

\subsection{Downstream Property Fine-Tuning}
In Stage II, the trajectory prediction heads used during pretraining are discarded and replaced with five property-specific MLP heads. The pretrained encoder is then fine-tuned for macroscopic property prediction using static formulation inputs. At inference time, the model predicts all five properties without requiring MD trajectories or additional simulations.

\section{Experiments}

\begin{table*}[t]
\centering
\small
\setlength{\tabcolsep}{2.5pt}
\begin{tabular}{@{}lcccccccccccc@{}}
\toprule
\multirow{2}{*}{Model}
& \multicolumn{2}{c}{Mean}
& \multicolumn{2}{c}{Density}
& \multicolumn{2}{c}{Dielectric}
& \multicolumn{2}{c}{Viscosity}
& \multicolumn{2}{c}{Diffusion}
& \multicolumn{2}{c}{Conductivity} \\
\cmidrule(lr){2-3}
\cmidrule(lr){4-5}
\cmidrule(lr){6-7}
\cmidrule(lr){8-9}
\cmidrule(lr){10-11}
\cmidrule(lr){12-13}
& $R^2$ & MAPE(\%)& $R^2$ & MAPE(\%)& $R^2$ & MAPE(\%)& $R^2$ & MAPE(\%)& $R^2$ & MAPE(\%)& $R^2$ & MAPE(\%)\\
\midrule

F-GCN
& 0.8564 & 5.53
& 0.9976 & 0.29
& 0.9160 & 5.18
& 0.3936 & 9.31
& 0.9851 & 4.72
& 0.9896 & 8.16 \\

MolSets
& 0.8877 & 9.10
& 0.9914 & 0.64
& 0.7424 & 7.45
& 0.7708 & 12.65
& 0.9605 & 10.27
& 0.9732 & 14.50 \\

SMI-TED-FT
& 0.8229 & 11.67
& 0.9725 & 1.00
& 0.8948 & 8.91
& 0.3784 & 21.00
& 0.9378 & 11.75
& 0.9310 & 15.69 \\

GeoMix
& 0.8631 & 16.06
& 0.8651 & 2.50
& 0.8940 & 14.44
& 0.9493 & 17.37
& 0.7657 & 21.11
& 0.8414 & 24.87 \\

Bamboo-mixer
& 0.8996 & 9.30
& 0.9977 & 0.27
& 0.8594 & 6.13
& 0.8612 & 8.75
& 0.7981 & 26.78
& 0.9817 & 4.58 \\

TIDE
& 0.9526 & 5.54
& 0.9958 & 0.43
& 0.9544 & 5.36
& 0.8423 & 8.38
& 0.9855 & 5.28
& 0.9848 & 8.24 \\

TIDE-HMS
& \textbf{0.9923} & \textbf{3.12}
& \textbf{0.9983} & \textbf{0.24}
& \textbf{0.9882} & \textbf{3.50}
& \textbf{0.9843} & \textbf{5.46}
& \textbf{0.9950} & \textbf{3.23}
& \textbf{0.9959} & \textbf{3.16} \\

\bottomrule
\end{tabular}
\caption{
Overall comparison of TIDE, TIDE-HMS and representative baselines on five electrolyte property prediction tasks.
}
\label{tab:overall_performance}
\end{table*}

\subsection{Experimental Setup}

\textbf{Dataset.} We use the SL-EDB (High-throughput Lithium-ion Battery Electrolyte Database), which contains 9,948 complete and valid electrolyte formulations generated through high-throughput molecular dynamics simulations \cite{1data}. After excluding formulations containing quaternary-ammonium salts, the dataset covers 10 lithium salts and 67 solvents, with salt concentrations ranging from 0.1 to 2.0 mol/kg and temperatures ranging from $-65$ to $80^\circ$C. Each record includes component SMILES strings, molar ratios, component types, temperature, salt concentration, a matched MD trajectory, and five computed physicochemical properties: density, relative dielectric constant, shear viscosity, lithium-ion self-diffusion coefficient, and ionic conductivity.

\textbf{Group Split and Trajectory Data Usage.} We group all records according to the unordered identities of their solvent and salt components, regardless of temperature, salt concentration, or molar ratio, and divide the resulting electrolyte-system groups into training, validation, and test sets with a ratio of 70\%/20\%/10\%. Consequently, no electrolyte system in the validation or test set appears in the training set under any condition, resulting in a formulation-system-level out-of-distribution (OOD) evaluation. During trajectory pretraining, only MD trajectories associated with the training split are used. All trajectory-target normalization statistics and property-label normalization statistics are also computed exclusively from the training split. The validation split is used only for checkpoint selection, while validation and test trajectories are never used for representation learning. The test split is accessed only for final evaluation.

\textbf{Baselines.} We compare TIDE and TIDE-HMS with five representative baselines spanning different electrolyte formulation representation paradigms. F-GCN \cite{2F-GCN} encodes individual molecular components using graph convolutional networks and aggregates their representations according to formulation proportions. MolSets \cite{2molsets} treats each formulation as a permutation-invariant set of molecular components. SMI-TED-FT \cite{2SMI-TED} adapts the formulation-level fine-tuning strategy of SMI-TED-IC to jointly predict the five electrolyte properties. GeoMix \cite{2geomix} explicitly models three-dimensional molecular geometry and intermolecular interactions, whereas Bamboo-mixer \cite{2bamboo} incorporates physical priors into static formulation representations. For a fair comparison, all baselines are adapted to the same five-property prediction task and evaluated using identical formulation inputs, the same formulation-system-level OOD split, target preprocessing procedures, and evaluation metrics.

\begin{table*}[t]
\centering
\small
\setlength{\tabcolsep}{1.0pt}
\begin{tabular}{@{}lllcccccccccccc@{}}
\toprule
\multirow{2}{*}{\shortstack{Mol.\\Rep.}}
& \multirow{2}{*}{Agg.}
& \multirow{2}{*}{Strategy}& \multicolumn{2}{c}{Mean}
& \multicolumn{2}{c}{Density}
& \multicolumn{2}{c}{Dielectric}
& \multicolumn{2}{c}{Viscosity}
& \multicolumn{2}{c}{Diffusion}
& \multicolumn{2}{c}{Conductivity} \\
\cmidrule(lr){4-5}
\cmidrule(lr){6-7}
\cmidrule(lr){8-9}
\cmidrule(lr){10-11}
\cmidrule(lr){12-13}
\cmidrule(lr){14-15}
&
&
& $R^2$ & MAPE(\%)& $R^2$ & MAPE(\%)& $R^2$ & MAPE(\%)& $R^2$ & MAPE(\%)& $R^2$ & MAPE(\%)& $R^2$ & MAPE(\%)\\
\midrule

\multirow{5}{*}{GNN}
& \multirow{3}{*}{SA}
& \textbf{TIDE-HMS}
& \textbf{0.9923}
& \textbf{3.12}
& \textbf{0.9983}
& \textbf{0.24}
& \textbf{0.9882}
& \textbf{3.50}
& \textbf{0.9843}
& \textbf{5.46}
& \textbf{0.9950}
& \textbf{3.23}
& \textbf{0.9959}
& \textbf{3.16} \\

&
& TIDE
& 0.9526
& 5.54
& 0.9958
& 0.43
& 0.9544
& 5.36
& 0.8423
& 8.38
& 0.9855
& 5.28
& 0.9848
& 8.24 \\

&
& None
& 0.8905
& 10.87
& 0.9807
& 0.90
& 0.9500
& 7.82
& 0.6705
& 8.81
& 0.9402
& 12.87
& 0.9108
& 23.97 \\

\cmidrule(lr){2-15}

& \multirow{2}{*}{WS}
& TIDE
& 0.9477
& 4.61
& 0.9965
& 0.35
& 0.9511
& 4.89
& 0.8136
& 7.49
& 0.9899
& 4.79
& 0.9873
& 5.56 \\

&
& None
& 0.8161
& 10.15
& 0.9804
& 0.95
& 0.9545
& 7.19
& 0.2846
& 12.57
& 0.9361
& 12.36
& 0.9250
& 17.68 \\

\midrule

\multirow{5}{*}{Morgan}
& \multirow{3}{*}{SA}
& TIDE-HMS
& 0.9376
& 6.78
& 0.9896
& 0.44
& 0.9296
& 5.17
& 0.8131
& 12.21
& 0.9674
& 9.01
& 0.9883
& 7.08 \\

&
& TIDE
& 0.9272
& 6.98
& 0.9909
& 0.68
& 0.9575
& 5.70
& 0.7255
& 10.97
& 0.9816
& 7.79
& 0.9808
& 9.77 \\

&
& None
& 0.7585
& 16.79
& 0.9674
& 1.19
& 0.9383
& 8.24
& 0.1835
& 26.39
& 0.9122
& 18.20
& 0.7910
& 29.94 \\

\cmidrule(lr){2-15}

& \multirow{2}{*}{WS}
& TIDE
& 0.9032
& 5.75
& 0.9922
& 0.49
& 0.9555
& 4.97
& 0.6105
& 8.27
& 0.9869
& 5.98
& 0.9707
& 9.05 \\

&
& None
& 0.8474
& 11.99
& 0.9832
& 0.82
& 0.9308
& 10.50
& 0.4998
& 14.27
& 0.9392
& 12.02
& 0.8840
& 22.34 \\

\bottomrule
\end{tabular}
\caption{
Ablation of trajectory pretraining strategies across molecular representations and formulation aggregation methods.
}
\label{tab:pretraining_ablation}
\end{table*}

\textbf{Training and metrics.} Pretraining and fine-tuning are each run for up to 600 epochs with a learning rate of $10^{-4}$ and a batch size of 32; the best validation checkpoint is evaluated on the test set. We report $R^2$ and MAPE on the held-out test set.

\subsection{Main Results}

Table~\ref{tab:overall_performance} compares TIDE and TIDE-HMS with five representative baselines across five electrolyte properties on SL-EDB. TIDE achieves a mean $R^2$ of 0.9526 and a mean MAPE of 5.54\%, exceeding all external baselines in mean $R^2$. This result suggests that trajectory-derived supervision can improve the predictive quality of static formulation representations. TIDE-HMS further raises mean $R^2$ to 0.9923 and reduces mean MAPE to 3.12\%, achieving the best overall performance on both metrics.

Among the transport properties, TIDE achieves high $R^2$ for diffusion coefficient and ionic conductivity. TIDE-HMS improves both metrics over TIDE for viscosity, diffusion coefficient, and ionic conductivity, with the largest $R^2$ gain for viscosity. These gains support the use of trajectory-derived supervision for predicting properties governed by molecular motion, coordination rearrangement, and collective ion transport.

\begin{table*}[t]
\centering
\small
\setlength{\tabcolsep}{11.2 pt}
\begin{tabular}{lccccccc}
\toprule
Variant
& Density
& Dielectric
& Viscosity
& Diffusion
& Conductivity
& Mean
& $\Delta$ Mean \\
\midrule

Full
& \textbf{0.9983}
& \textbf{0.9882}
& \textbf{0.9843}
& \textbf{0.9950}
& \textbf{0.9959}
& \textbf{0.9923}
& -- \\

w/o Atom
& 0.9968
& 0.9785
& 0.9795
& 0.9920
& 0.9888
& 0.9871
& $-0.0052$ \\

w/o Functional Group
& 0.9970
& 0.9695
& 0.9765
& 0.9922
& 0.9775
& 0.9825
& $-0.0098$ \\

w/o Molecule
& 0.9967
& 0.9820
& 0.9080
& 0.9610
& 0.9580
& 0.9611
& $-0.0312$ \\

w/o Formulation
& 0.9960
& 0.9800
& 0.9380
& 0.9770
& 0.9750
& 0.9732
& $-0.0191$ \\

\bottomrule
\end{tabular}
\caption{
Leave-one-scale-out ablation of TIDE-HMS on the GNN-SA backbone.
}
\label{tab:scale_ablation}
\end{table*}

\subsection{Ablation Studies}

\subsubsection{Ablation on Pretraining Strategies}
We evaluate TIDE on four formulation backbones that pair Morgan fingerprints \cite{4.3Rogers} or molecular GNNs with weighted-sum (WS) or self-attention (SA) aggregation. We also evaluate TIDE-HMS on GNN-SA and Morgan-SA to assess hierarchical scale alignment. All variants use the same data splits, downstream tasks, and optimization settings.

Table~\ref{tab:pretraining_ablation} shows that TIDE improves mean $R^2$ on all four backbones and reduces mean MAPE by 5.33--9.81 percentage points relative to the corresponding models without pretraining. The gains are particularly pronounced for transport properties. For example, viscosity $R^2$ increases by 0.542 on Morgan-SA and 0.529 on GNN-WS. TIDE-HMS further improves both mean metrics on GNN-SA and Morgan-SA, with the largest additional $R^2$ gain on GNN-SA coming from viscosity. The gains on Morgan-SA with molecule- and formulation-level alignment suggest that hierarchical supervision also benefits coarser molecular representations.

\begin{figure*}[t]
\centering
\includegraphics[width=0.70\textwidth]{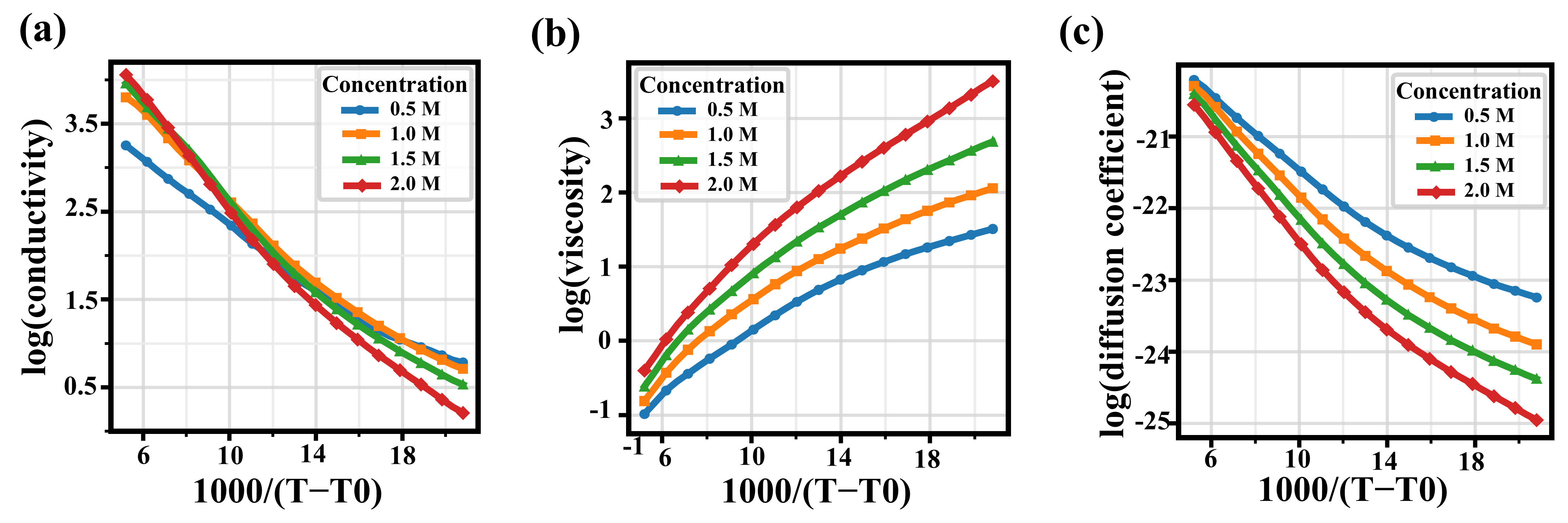}
\caption{VTF-style physical-consistency analyses of (a) conductivity, (b) viscosity, (c) diffusion coefficient.}
\end{figure*}

\begin{figure*}[t]
\centering
\includegraphics[width=0.70\textwidth]{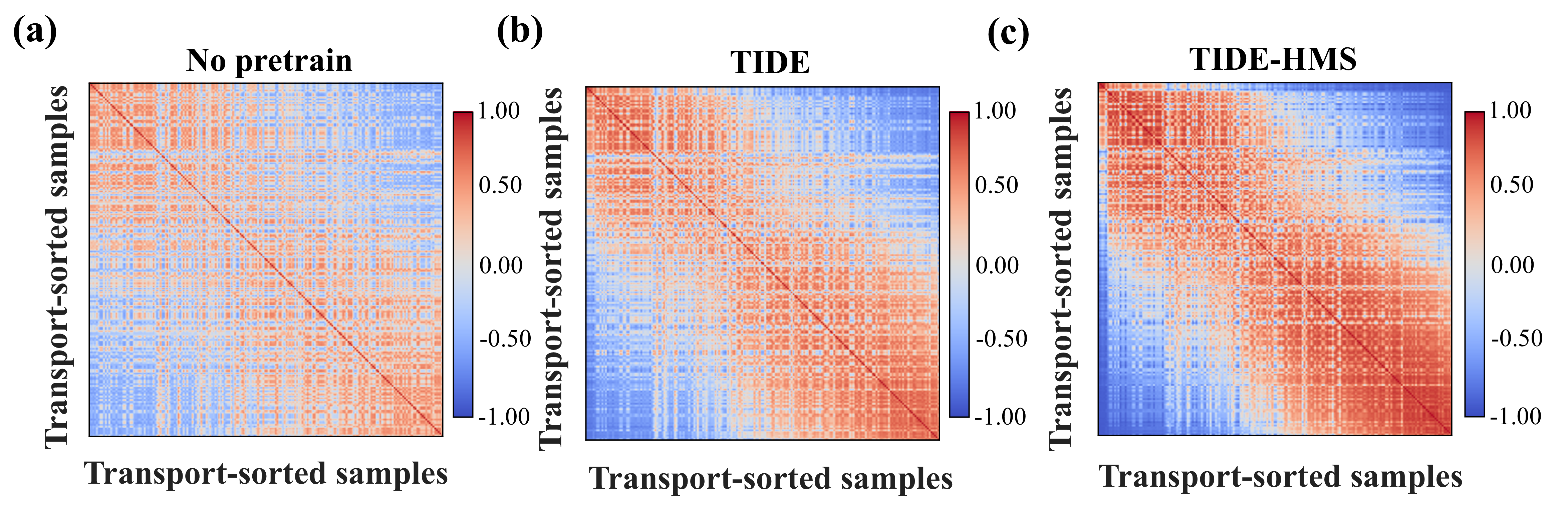}
\caption{Transport-sorted embedding similarity matrices with (a) no pretraining, (b) TIDE, (c) TIDE-HMS.}
\end{figure*}

\subsubsection{Leave-One-Scale-Out Ablation}

As shown in Table~\ref{tab:scale_ablation}, we conduct leave-one-scale-out experiments on GNN-SA-based TIDE-HMS by individually removing the atom, functional-group, molecule, or formulation-level trajectory target while keeping all other settings unchanged. Removing any single target reduces the mean $R^2$ from 0.9923, confirming that the four trajectory signals provide complementary rather than redundant supervision. Removing the molecule-level target causes the largest mean drop (0.0312) and the largest $R^2$ drop for viscosity, diffusion coefficient, and conductivity. Removing the formulation-level target causes the next largest mean drop (0.0191), followed by the functional-group and atom targets. Overall, the contribution ranking confirms the complementary roles of trajectory supervision across scales, with higher-level dynamic targets contributing most strongly to transport-property prediction.

\subsubsection{Scale Matching and Gradient Routing Ablation}

\begin{table}[t]
\centering
\small
\setlength{\tabcolsep}{4pt}
\begin{tabular}{@{}lcc@{}}
\toprule
Setting & Mean $R^2$ & Mean MAPE (\%) \\
\midrule
TIDE (formulation heads) & 0.9526 & 5.54 \\
Matched, no routing & 0.9770 & 4.10 \\
Mismatched, no routing & 0.9470 & 5.85 \\
TIDE-HMS (matched, routed) & \textbf{0.9923} & \textbf{3.12} \\
\bottomrule
\end{tabular}
\caption{Ablations of scale matching and gradient routing on SL-EDB. Both metrics are averaged over the five properties.}
\label{tab:scale_matching_and_routing}
\end{table}

Table~\ref{tab:scale_matching_and_routing} evaluates scale matching and gradient routing across four configurations with the same backbone. In the reference TIDE configuration, all trajectory prediction heads use the formulation-level readout, and gradient routing is disabled. With routing kept off, matching each trajectory descriptor to its corresponding readout yields a mean $R^2$ of 0.9770, compared with 0.9470 for mismatched readouts and 0.9526 for TIDE. The difference between the matched and mismatched configurations indicates that the pairing between descriptors and readouts matters when distributing supervision across scales. Finally, with the matched readouts held fixed, enabling gradient routing further increases mean $R^2$ from 0.9770 to 0.9923 and reduces mean MAPE from 4.10\% to 3.12\%.

\subsection{Model Analysis}

\subsubsection{Physical Consistency under Continuous Conditions}

We select LiTFSI/DME as a representative electrolyte system and continuously vary the temperature from $-65$ to $80\,^\circ$C and the salt concentration from 0.1 to 2.0 mol/kg to evaluate the physical consistency of the temperature--concentration responses learned by TIDE-HMS. As temperature increases, density, dielectric constant, and viscosity decrease, whereas diffusion and conductivity increase; as shown in Fig.3, viscosity, diffusion, and conductivity also exhibit approximately linear VTF-type trends \cite{4VTF-typetrend}. Along the concentration axis, density and viscosity generally increase, while dielectric constant and diffusion generally decrease. Conductivity exhibits either an interior or boundary maximum, with the apparent optimal concentration shifting toward higher concentrations as temperature increases, reflecting the competition between increasing charge-carrier density and decreasing ionic mobility \cite{4LiTFSIglyme}. These continuous and coupled trends indicate that TIDE-HMS learns physically meaningful temperature--concentration dependencies rather than merely fitting discrete property labels. 
\subsubsection{Representation Organization}
We analyze the formulation-level embeddings of three GNN-SA variants: without pretraining, with TIDE, and with TIDE-HMS, focusing on conductivity, viscosity, and diffusion, where the largest performance gains are observed. As shown in Fig.4, the no-pretraining model produces fragmented cosine-similarity patterns, whereas TIDE improves local property consistency. TIDE-HMS exhibits the clearest block structures and the strongest correspondence between embedding similarity and transport-property values, indicating that hierarchical trajectory alignment organizes static formulation representations into a more coherent and transport-aware embedding space.

\section{Discussion}
The results show that trajectory-informed pretraining is particularly beneficial for transport properties, including viscosity, diffusion, and conductivity, which are governed by time-dependent processes such as molecular rearrangement, translational motion, ion coordination, solvation-shell exchange, and correlated ionic transport \cite{5DynamicHeterogeneity}. By supervising these microscopic dynamics, TIDE enables static encoders to acquire useful dynamic priors. The further gains of TIDE-HMS demonstrate the importance of scale-matched supervision, where coordination, solvation environment, molecular displacement, and dynamic heterogeneity are aligned with atom-, functional-group-, molecule-, and formulation-level representations, respectively. The improvements therefore arise from both trajectory supervision and its physically consistent hierarchical alignment.

The reliability of the framework is currently supported mainly within the temperature, concentration, and chemical ranges represented in the training data. Extrapolation to extreme conditions may be less reliable because electrolyte properties can vary sharply and nonlinearly. Moreover, because both trajectory targets and property labels are derived from MD simulations, performance may depend on the force fields, simulation protocols, and property-estimation methods used. Further validation is therefore required for experimental data, unseen molecular species, and broader chemical spaces. Future work may incorporate experimental calibration, uncertainty estimation, and richer dynamic descriptors while preserving trajectory-free inference.

\section{Conclusion}
This work demonstrates that microscopic trajectory information can be distilled into reusable supervision for learning static electrolyte representations. TIDE enables this transfer by using MD trajectories only during pretraining, while retaining trajectory-free formulation-level prediction at inference time. TIDE-HMS further improves this process by aligning trajectory-derived targets with latent representations of matching physical granularity, showing that the effectiveness of dynamic supervision depends not only on introducing trajectory information, but also on preserving its scale correspondence. Together, TIDE and TIDE-HMS provide an efficient bridge between costly molecular simulations and high-throughput electrolyte property prediction, yielding transport-aware representations without increasing inference-time requirements.

\section*{Acknowledgments}
This work is financially supported in part by the Strategic Priority Research Program of the Chinese Academy of Sciences under Grant XDA0680301, the National Natural Science Foundation of China under Grants 72688101 and 72293575, as well as the Young Scientists Fund of the State Key Laboratory of Multimodal Artificial Intelligence Systems under Grant E6S9020703.

\FloatBarrier

\clearpage

\appendix
\section*{Appendix}
\setcounter{secnumdepth}{0}
\setcounter{figure}{0}
\setcounter{table}{0}
\renewcommand{\thefigure}{A\arabic{figure}}
\renewcommand{\thetable}{A\arabic{table}}

\section{Experimental Details}

For a fair comparison, we evaluate five representative baselines, including F-GCN, MolSets, SMI-TED-FT, GeoMix, and Bamboo-Mixer, under the same five-property electrolyte prediction task. Instead of directly adopting results from their original single-property settings, we reproduce or adapt their representation learning modules and prediction heads for joint prediction of density, dielectric constant, viscosity, diffusion coefficient, and ionic conductivity. All baselines use the same input formulation information, chemistry-group-based OOD split, target transformations, and evaluation metrics as TIDE, while preserving their original architectural designs and optimization strategies whenever possible. None of the baselines uses molecular dynamics trajectories or trajectory-derived supervision.

\paragraph{Unified data and evaluation.}
Each sample consists of solvent and lithium-salt identities, component molar ratios, salt concentration, and temperature. The prediction targets include density, relative dielectric constant, viscosity, lithium-ion self-diffusion coefficient, and ionic conductivity. Density is standardized using z-score normalization. Relative dielectric constant, viscosity, and conductivity are transformed by $\log(1+x)$ followed by z-score normalization, while diffusion coefficient is transformed by $\log_{10}(x)$ followed by z-score normalization. All normalization statistics are calculated exclusively from the training split.

\paragraph{F-GCN.}
We reproduce F-GCN based on the FGCN\_optimized implementation from the IBM SMI-TED-IC repository. Each solvent and salt molecule is converted from SMILES into an RDKit molecular graph with explicit hydrogens. Atom features are represented using 100-dimensional atomic-number encodings scaled by Pauling electronegativity. Bond adjacency matrices are augmented with self-loops and normalized during message passing.

Each component is encoded independently by a four-layer graph convolutional network with \texttt{tanh} activation and mean pooling, producing a 100-dimensional component representation. Component embeddings are weighted by their molar fractions, concatenated with standardized temperature, and passed to a $200\rightarrow100\rightarrow5$ regression head. The model is trained end-to-end with MSE loss in transformed target space using Adam ($1\times10^{-4}$ learning rate, batch size 32). Training is performed for up to 600 epochs with plateau learning-rate scheduling and early stopping (patience 50).

\paragraph{MolSets.}
We reproduce the set-based molecular mixture architecture from the official MolSets implementation. Each component is represented as an RDKit molecular graph with 13-dimensional atom features. Solvent and salt encoders use three GraphSAGE layers with 16 hidden channels, followed by graph pooling and projection into 32-dimensional molecular embeddings.

Self-attention is applied over solvent embeddings, and the resulting representations are aggregated using solvent molar fractions. The mixture representation is concatenated with the salt embedding, standardized salt molality, and temperature, followed by a $66\rightarrow16\rightarrow16\rightarrow5$ ReLU regression head. Models are trained end-to-end using transformed-space MSE with AdamW ($1\times10^{-3}$ learning rate, weight decay $1\times10^{-4}$, batch size 32) for up to 600 epochs.

\paragraph{SMI-TED-FT.}
SMI-TED-FT is constructed from the general SMI-TED-Light foundation checkpoint. Each electrolyte formulation is serialized as an ordered sequence of canonical component SMILES and molar percentages separated by \texttt{<sep>} tokens. Duplicate components are merged, and component fractions are normalized jointly.

The formulation sequence is encoded by the pretrained SMI-TED-Light Transformer and projection module, producing a 768-dimensional formulation representation. Standardized temperature is concatenated with this representation and passed through two GELU residual layers and a five-output prediction head. The encoder is frozen during the first 10 epochs and subsequently fine-tuned with smaller learning rates than the prediction head. Training minimizes masked macro MAE in transformed target space using mixed precision and cosine annealing.

\paragraph{GeoMix.}
We retain the original GeoMix pipeline, where three-dimensional solvent and salt structures are encoded by EGNN modules followed by geometric interaction layers and Transformer pooling. Atom features include scaled atomic numbers, component ratios, and element encodings. The resulting formulation representation is combined with temperature, inverse temperature, and salt concentration before projection into a 128-dimensional feature vector.

The feature vector is processed by a shared $128\rightarrow256\rightarrow256\rightarrow5$ MLP. Both the geometric encoder and prediction head are trained jointly using masked MSE loss in transformed target space with AdamW ($1\times10^{-4}$ learning rate and weight decay, batch size 32).

\paragraph{Bamboo-Mixer.}
We use the MolMix pathway of Bamboo-Mixer and initialize the molecular encoder and formulation aggregation modules from released checkpoints. Each electrolyte formulation is converted into Bamboo's formulation representation using canonical atom-mapped SMILES, component ratios, salt concentration, and temperature.

The pretrained molecular embedding module is frozen, while formulation aggregation modules remain trainable. The resulting formulation representation is concatenated with temperature and concentration features and passed through a shared $400\rightarrow256\rightarrow256\rightarrow5$ MLP. The model is optimized using masked MSE loss with AdamW ($1\times10^{-4}$ learning rate and weight decay, batch size 32).

\paragraph{Training protocol.}
All methods use the same Group Split manifest. Samples sharing identical unordered solvent and salt identities are assigned to the same subset regardless of temperature, concentration, or composition ratio, resulting in a chemistry-group OOD split with approximately 70\%, 20\%, and 10\% training, validation, and test ratios.

No adapter introduces record-level random splitting. Model checkpoints are selected according to validation objectives: F-GCN and MolSets use validation MSE, SMI-TED-FT uses masked macro MAE, and GeoMix and Bamboo use masked MSE. Validation $R^2$ is reported only for analysis and is not used for checkpoint selection. Final metrics are computed after inverse transformation to physical units, and the test split is accessed only for final evaluation.

Therefore, all baseline results reported in this work are obtained by reproducing or adapting existing methods under the unified five-property prediction setting rather than directly copying results from their original single-task experiments.

\section{SL-EDB Dataset Documentation}

We use SL-EDB, a high-throughput molecular dynamics dataset containing more than 10,000 multicomponent electrolyte formulations across 67 solvents and 15 salts. It provides density, relative dielectric constant, viscosity, Li$^+$ self-diffusion coefficient, ionic conductivity, and the corresponding all-atom MD trajectories generated under a standardized simulation protocol~\cite{app-1data}. In this study, formulations containing quaternary ammonium salts are excluded to focus on lithium-salt liquid electrolytes. The trajectories are used only during training, while inference requires only static formulation information.

The raw SL-EDB data are not publicly available and cannot be redistributed by the authors because access and redistribution are controlled by the original data owner. Existing public datasets are not scientifically sufficient for this study because they generally lack sample-wise alignment among electrolyte formulations, temporally ordered MD trajectories, and all five properties generated under a consistent protocol. To support reproducibility, we provide the model implementation, data schema, preprocessing procedures, trajectory-target definitions, data-splitting strategy, and training configurations.

\section{Prediction Results}

\begin{figure*}[t]
  \centering
  \includegraphics[width=0.75\textwidth]{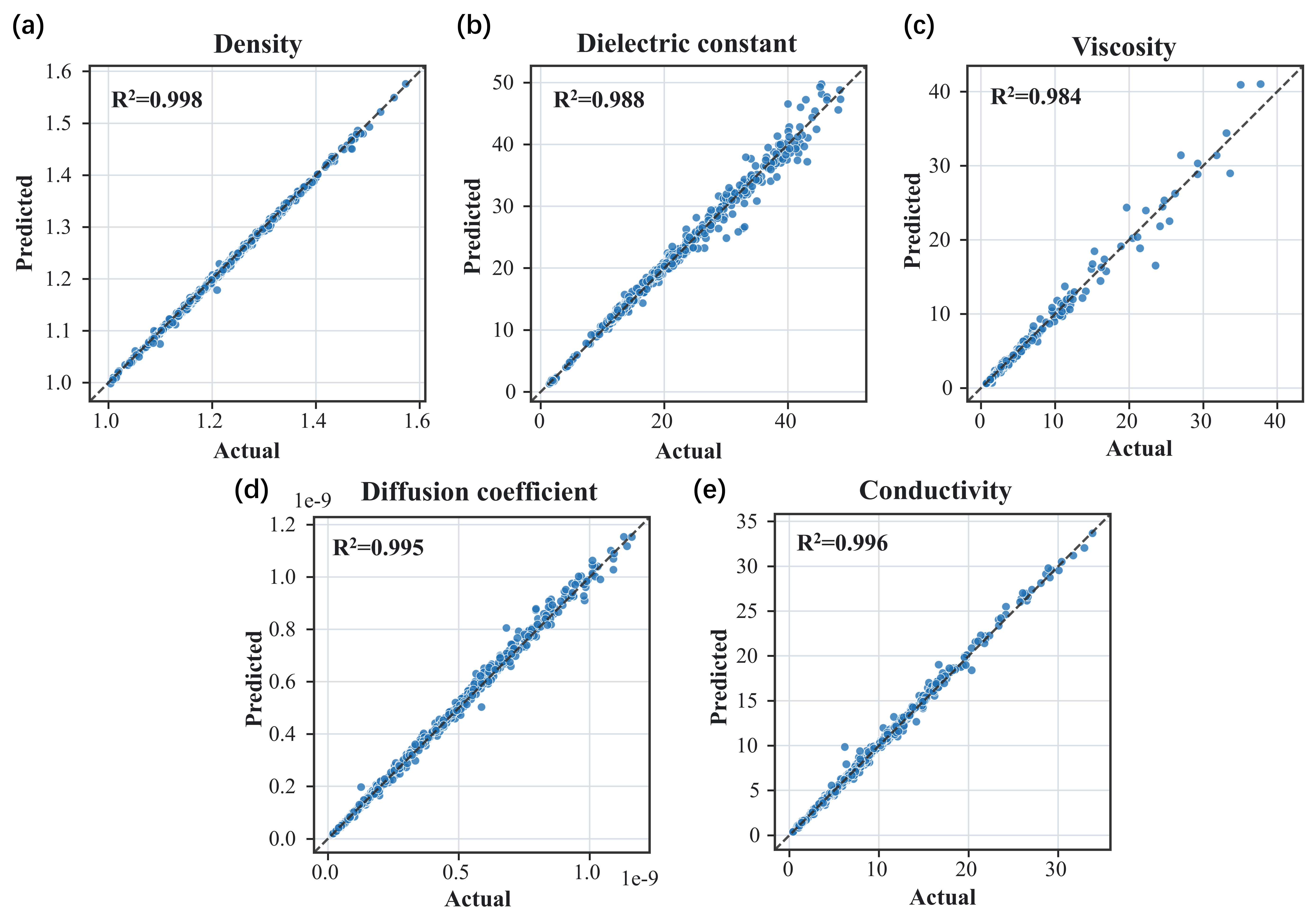}
  \caption{Prediction performance of TIDE-HMS on the test set for five electrolyte properties. The panels correspond to (a) density, (b) dielectric constant, (c) viscosity, (d) diffusion coefficient, and (e) conductivity.}
  \label{fig:s1}
\end{figure*}

Figure \ref{fig:s1} presents the predicted-versus-actual results of TIDE-HMS on the test set for the five electrolyte properties. The predictions are closely distributed along the ideal $y=x$ line across all tasks, with $R^2$ values of 0.998, 0.988, 0.984, 0.995, and 0.996 for density, dielectric constant, viscosity, diffusion coefficient, and conductivity, respectively. Although slightly larger deviations are observed for dielectric constant and viscosity, the overall agreement between the predicted and reference values demonstrates that TIDE-HMS achieves consistently high predictive accuracy across both thermodynamic and transport-related properties.

\section{Frozen-Backbone Transfer Evaluation on OEDB}

\subsubsection{Dataset and Evaluation Protocol}
To further evaluate whether the electrolyte representations learned on SL-EDB can generalize to an independent liquid-electrolyte database, we conduct a frozen-backbone transfer evaluation on OEDB~\cite{app-Nakamura2026OEDB}. OEDB is a public liquid-electrolyte database generated through high-throughput molecular dynamics simulations and provides multiple thermodynamic, transport, and coordination-related properties. To ensure consistency with the lithium-based electrolyte systems considered in SL-EDB, we retain only the Li-salt subset of OEDB for this evaluation. We consider eight prediction targets: density, viscosity, cation diffusivity, anion diffusivity, solvent diffusivity, cation–anion coordination, cation–solvent coordination, and ionic conductivity.
For each model, the molecular and formulation representation modules trained on SL-EDB are retained and frozen. Newly initialized property-specific prediction heads are then trained using the OEDB training split, while the pretrained encoders are not updated. All models use the same random 80/10/10 training, validation, and test split. This protocol evaluates whether the representations learned from SL-EDB contain information that can be directly transferred to a chemically distinct liquid-electrolyte database, rather than measuring the capacity of full-model retraining on OEDB.
The compared methods include TIDE-HMS, TIDE, Bamboo-Mixer, GeoMix, SMI-TED-FT, MolSets, and F-GCN. For a fair comparison, all methods use the same OEDB split, prediction targets, and evaluation metrics. Performance is evaluated using the coefficient of determination \(R^2\), and the mean \(R^2\) is computed across the eight properties.

\subsubsection{Results and Discussion}

Table~\ref{tab:oedb_transfer} reports the frozen-backbone transfer performance on the Li-salt subset of OEDB. TIDE-HMS achieves the highest mean \(R^2\) of 0.9097 across the eight prediction tasks, followed by TIDE with a mean \(R^2\) of 0.8913. Bamboo-Mixer and GeoMix obtain mean \(R^2\) values of 0.8844 and 0.8554, respectively, while SMI-TED-FT, MolSets, and F-GCN achieve 0.8346, 0.6718, and 0.6717. Since only the prediction heads are optimized on OEDB, this performance gap indicates that trajectory-informed pretraining produces more transferable electrolyte representations than methods relying only on static formulation supervision.

More importantly, TIDE-HMS and TIDE exhibit particularly strong performance on transport-related properties. TIDE-HMS achieves the best results on all three diffusivity tasks, obtaining \(R^2\) values of 0.9760, 0.9685, and 0.9775 for cation, anion, and solvent diffusivity, respectively. TIDE also performs strongly on transport-related targets, achieving the best ionic conductivity result of \(R^2=0.8575\) and a competitive viscosity result of \(R^2=0.8030\). These results show that both TIDE and TIDE-HMS are especially effective at transferring information relevant to molecular mobility and ion transport.

Beyond transport properties, TIDE-HMS also achieves the best density result of \(R^2=0.9988\) and the best cation--anion coordination result of \(R^2=0.9720\). Bamboo-Mixer yields the best cation--solvent coordination result of \(R^2=0.7930\), while GeoMix slightly outperforms the other methods on viscosity with \(R^2=0.8032\). Nevertheless, TIDE-HMS remains the most balanced method across heterogeneous thermodynamic, transport, and coordination-related properties, leading to the best overall average performance.

These findings are physically meaningful because diffusivity, viscosity, and ionic conductivity are governed by microscopic molecular motion, ion association, solvation rearrangement, and collective transport processes, which are difficult to infer from static molecular structures and formulation descriptors alone. Because the encoders remain frozen during OEDB training, the strong performance of TIDE-HMS and TIDE on these transport-related tasks provides direct evidence that trajectory-derived supervision transfers dynamic information into static electrolyte representations.

The comparison between TIDE and TIDE-HMS further suggests that hierarchical multi-scale alignment improves the overall transferability of dynamically informed representations. TIDE achieves the best conductivity result, indicating that shared trajectory supervision already captures strong transport-related signals. TIDE-HMS, however, provides consistently stronger performance across the three diffusivity tasks, cation--anion coordination, and overall mean \(R^2\), suggesting that scale-matched hierarchical supervision better organizes the transferred dynamic information for diverse downstream properties.

Overall, the frozen-backbone evaluation on the Li-salt subset of OEDB demonstrates that TIDE and TIDE-HMS do not merely fit the property distributions of SL-EDB. Instead, they learn representations that remain informative when transferred to an independent liquid-electrolyte database. Their particularly strong performance on diffusivity and conductivity supports the central motivation of trajectory-informed representation learning: microscopic dynamics observed during training can be distilled into static formulation representations and subsequently reused for trajectory-free property prediction.

\begin{table*}[t]
\centering

\scriptsize
\resizebox{\textwidth}{!}{%
\begin{tabular}{lccccccccc}
\toprule
Model
& Density
& Viscosity
& Cation Diff.
& Anion Diff.
& Solvent Diff.
& Cation--Anion Coord.
& Cation--Solvent Coord.
& Conductivity
& Mean \(R^2\) \\
\midrule

TIDE-HMS
& 0.9988
& 0.7578
& 0.9760
& 0.9685
& 0.9775
& 0.9720
& 0.7792
& 0.8474
& 0.9097 \\

TIDE
& 0.9961
& 0.8030
& 0.9053
& 0.9289
& 0.9405
& 0.9529
& 0.7461
& 0.8575
& 0.8913 \\

Bamboo-Mixer
& 0.9960
& 0.7600
& 0.9099
& 0.9306
& 0.9608
& 0.9446
& 0.7930
& 0.7802
& 0.8844 \\

GeoMix
& 0.9574
& 0.8032
& 0.8945
& 0.9036
& 0.9280
& 0.8852
& 0.6489
& 0.8221
& 0.8554 \\

SMI-TED-FT
& 0.9687
& 0.7196
& 0.9347
& 0.8948
& 0.9177
& 0.8746
& 0.6152
& 0.7517
& 0.8346 \\

MolSets
& 0.8342
& 0.6158
& 0.9010
& 0.9338
& 0.9373
& 0.3765
& 0.3123
& 0.4636
& 0.6718 \\

F-GCN
& 0.8564
& 0.5430
& 0.8705
& 0.8438
& 0.7623
& 0.4839
& 0.3059
& 0.7079
& 0.6717 \\

\bottomrule
\end{tabular}%
}
\caption{
Frozen-backbone transfer performance on the Li-salt subset of OEDB.
}
\label{tab:oedb_transfer}
\end{table*}

\section{Analysis of Trajectory-Informed Pretraining}

We evaluate whether TIDE learns physically meaningful dynamics from static formulation inputs through trajectory-target prediction and shuffled-target controls.

\subsubsection{Multi-Scale Trajectory Prediction}
For each formulation, TIDE predicts four length-100 sequences at the atom, functional-group, molecule, and formulation scales. During pretraining, the standardized Huber loss decreases from 0.4297 to 0.1262 over 600 epochs. On the test set, the four trajectory targets achieve an average $R^2$ of 0.91, demonstrating that substantial dynamic information can be inferred from static molecular structures, formulation composition, and environmental conditions. These results support the use of multi-scale trajectory targets as effective supervision for trajectory-informed representation learning.

\subsubsection{Shuffled-Target Controls}

\begin{table*}[t]
\centering

\scriptsize
\resizebox{\textwidth}{!}{%
\begin{tabular}{lcccccccccccc}
\toprule
\multirow{2}{*}{Model} & \multicolumn{2}{c}{Density}
& \multicolumn{2}{c}{Dielectric}
& \multicolumn{2}{c}{Viscosity}
& \multicolumn{2}{c}{Diffusion}
& \multicolumn{2}{c}{Conductivity}
& \multicolumn{2}{c}{Mean} \\
\cmidrule(lr){2-3}
\cmidrule(lr){4-5}
\cmidrule(lr){6-7}
\cmidrule(lr){8-9}
\cmidrule(lr){10-11}
\cmidrule(lr){12-13}
& $R^2\uparrow$ & MAPE (\%)$\downarrow$
& $R^2\uparrow$ & MAPE (\%)$\downarrow$
& $R^2\uparrow$ & MAPE (\%)$\downarrow$
& $R^2\uparrow$ & MAPE (\%)$\downarrow$
& $R^2\uparrow$ & MAPE (\%)$\downarrow$
& $R^2\uparrow$ & MAPE (\%)$\downarrow$ \\
\midrule

No pretraining
& 0.9807 & 0.90
& 0.9500 & 7.82
& 0.6705 & 8.81
& 0.9402 & 12.87
& 0.9108 & 23.97
& 0.8905 & 10.87 \\

Temporal-shuffled
& 0.9915 & 0.50
& 0.9650 & 6.12
& 0.7900 & 7.53
& 0.9500 & 11.15
& 0.9400 & 16.83
& 0.9273 & 8.43 \\

Case-shuffled
& 0.9750 & 1.11
& 0.9400 & 8.95
& 0.6100 & 9.45
& 0.9200 & 16.42
& 0.8850 & 30.27
& 0.8660 & 13.24 \\

\textbf{Real trajectories}
& \textbf{0.9983} & \textbf{0.24}
& \textbf{0.9882} & \textbf{3.50}
& \textbf{0.9843} & \textbf{5.46}
& \textbf{0.9950} & \textbf{3.23}
& \textbf{0.9959} & \textbf{3.16}
& \textbf{0.9923} & \textbf{3.12} \\

\bottomrule
\end{tabular}%
}

\caption{
Control experiments with real and shuffled trajectory supervision.
}
\label{tab:shuffled}
\end{table*}

As shown in Table \ref{tab:shuffled}, we construct two controls using the same architecture and training protocol.
\textit{Temporal-shuffled} randomly permutes the 100 frames within each formulation, preserving target distributions while destroying temporal order. This reduces the mean $R^2$ from 0.9923 to 0.9273 and increases the mean MAPE from 3.12\% to 8.43\%, with larger degradation for viscosity, diffusion, and conductivity.
\textit{Case-shuffled} reassigns complete trajectory sequences across formulations, preserving their internal temporal structure but breaking formulation--trajectory correspondence. The mean $R^2$ decreases to 0.8660 and the mean MAPE increases to 13.24\%, performing worse than the no-pretraining baseline ($R^2=0.8905$, MAPE $=10.87\%$). This negative transfer indicates that TIDE benefits from both temporal organization and physically correct formulation--trajectory pairing.

\subsubsection{Partial Trajectory Availability}

Table~\ref{tab:trajectory_availability} examines how the fraction of training trajectories available for pretraining affects downstream prediction performance. We evaluate six coverage levels from 0\% to 100\%. At 0\% coverage, the model is trained directly on property labels. The largest improvement between adjacent coverage levels occurs when coverage increases from 25\% to 50\%, with mean $R^2$ rising from 0.9192 to 0.9764 and mean MAPE falling from 8.07\% to 4.45\%. Further increases in coverage yield smaller gains. At 75\% coverage, mean $R^2$ reaches 0.9889 and mean MAPE falls to 3.82\%. These results indicate that trajectory-informed pretraining can substantially improve downstream property prediction on SL-EDB even when trajectories are available for only a subset of the training data.

\begin{table*}[t]
\centering
\small
\begin{tabular*}{\textwidth}{@{\extracolsep{\fill}}lcccccc@{}}
\toprule
Trajectory availability & 0\% & 10\% & 25\% & 50\% & 75\% & 100\% \\
\midrule
Mean $R^2$ & 0.8905 & 0.9005 & 0.9192 & 0.9764 & 0.9889 & 0.9922 \\
Mean MAPE (\%) & 10.87 & 8.59 & 8.07 & 4.45 & 3.82 & 3.19 \\
\bottomrule
\end{tabular*}
\caption{Prediction performance with partial trajectory availability during pretraining.}
\label{tab:trajectory_availability}
\end{table*}

\section{Physical Consistency under Continuous Conditions }
\begin{figure*}[t]
  \centering
  \includegraphics[width=1.0\textwidth]{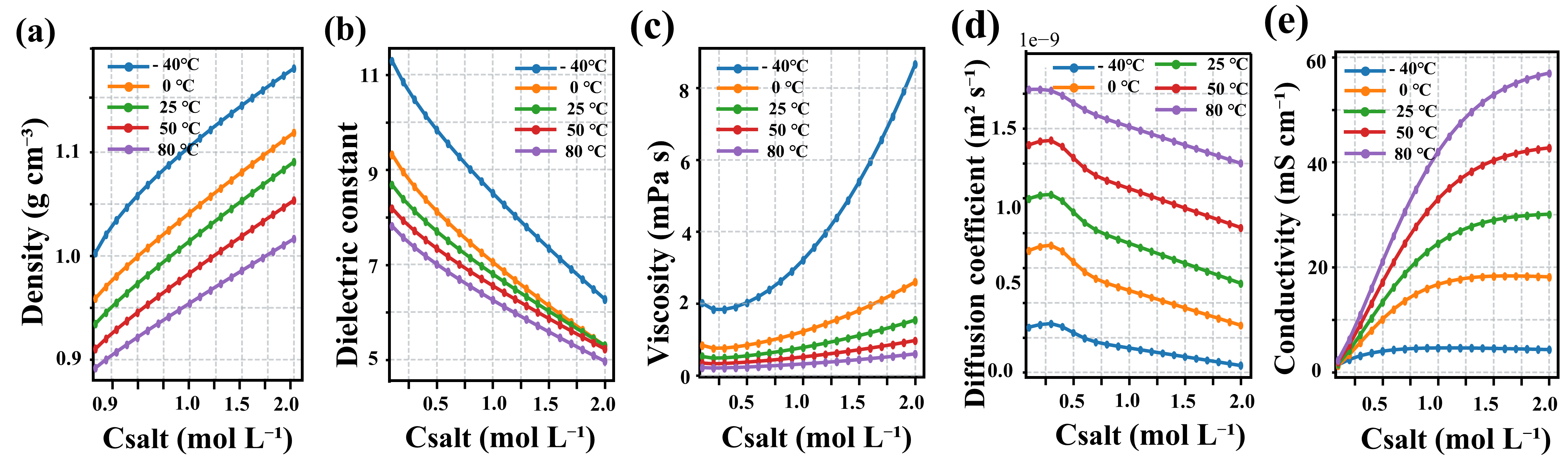}
  \caption{TIDE-HMS predictions of five electrolyte properties over continuous salt concentrations at different temperatures. The panels show the concentration-dependent variations in (a) density, (b) dielectric constant, (c) viscosity, (d) diffusion coefficient, and (e) conductivity.}
  \label{fig:s2}
\end{figure*}

Figure \ref{fig:s2} further examines the continuous concentration-dependent predictions of TIDE-HMS at temperatures ranging from $-40$ to $80\,^{\circ}\mathrm{C}$. Density generally increases with salt concentration, whereas the dielectric constant decreases continuously. Viscosity rises markedly at high concentrations, particularly at low temperatures, while the diffusion coefficient decreases as concentration increases. Conductivity initially increases with concentration and then gradually approaches a plateau or weak maximum, reflecting the competing effects of increasing charge-carrier concentration and reduced ionic mobility. Across all properties, the predicted curves vary smoothly with both temperature and concentration and exhibit physically consistent temperature dependencies, supporting the ability of TIDE-HMS to learn continuous and coherent property–condition relationships.

\begin{figure*}[t]
  \centering
  \includegraphics[width=\textwidth]{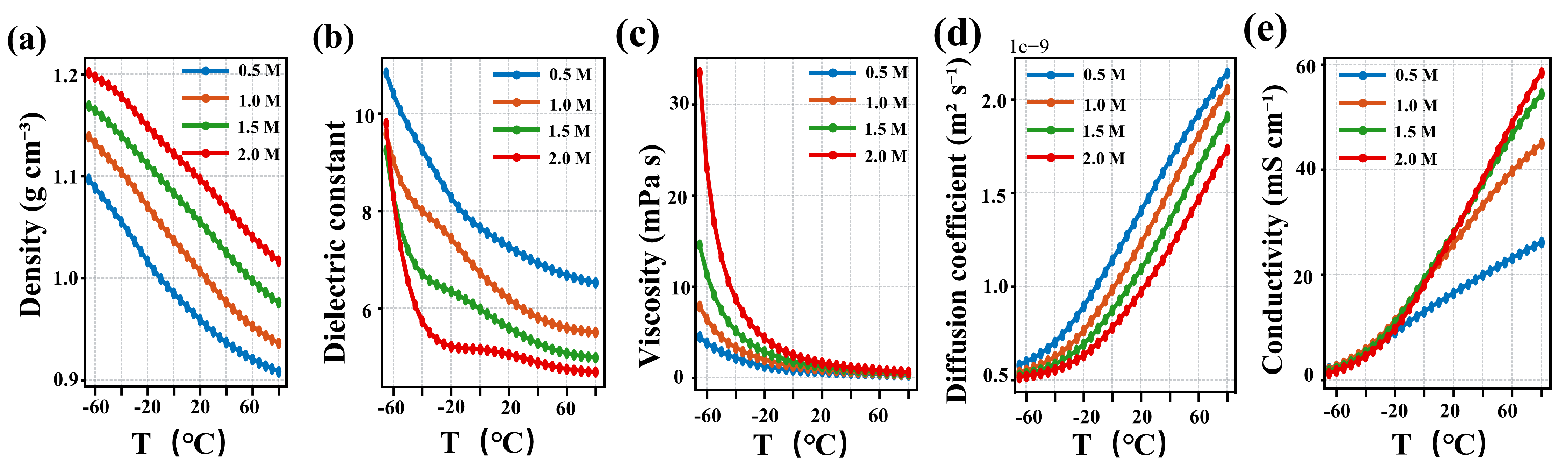}
  \caption{TIDE-HMS predictions of five electrolyte properties over continuous temperatures at different salt concentrations. The panels show the temperature-dependent variations in (a) density, (b) dielectric constant, (c) viscosity, (d) diffusion coefficient, and (e) conductivity.}
  \label{fig:s3}
\end{figure*}

Figure \ref{fig:s3} examines the temperature-dependent predictions of TIDE-HMS at salt concentrations from 0.5 to 2.0 M. As temperature increases, the predicted density, dielectric constant, and viscosity decrease, with viscosity showing the strongest nonlinear temperature dependence, particularly at high concentrations and low temperatures. In contrast, the diffusion coefficient and ionic conductivity increase continuously with temperature, indicating enhanced molecular and ionic mobility. Higher salt concentrations generally lead to greater density and viscosity and lower diffusion coefficients, while conductivity increases with concentration over the investigated range. The smooth and physically coherent trends across different concentrations further demonstrate that TIDE-HMS captures coupled temperature–concentration effects rather than producing isolated point wise predictions.

\begin{figure*}[t]
  \centering
  \includegraphics[width=\textwidth]{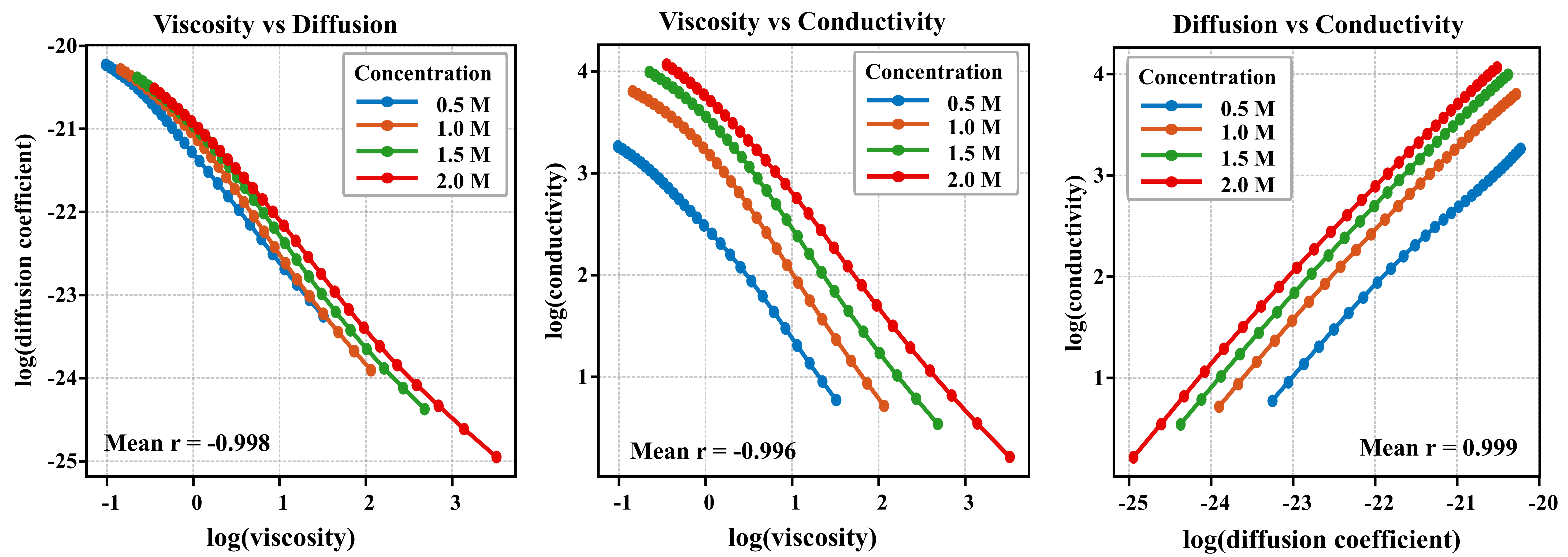}
  \caption{Correlations among three transport properties predicted by TIDE-HMS. The panels show the log-scale relationships between (a) viscosity and diffusion coefficient, (b) viscosity and conductivity, and (c) diffusion coefficient and conductivity.}
  \label{fig:s4}
\end{figure*}

Figure \ref{fig:s4} analyzes the relationships among the three transport-related properties predicted by TIDE-HMS at different salt concentrations. On the logarithmic scale, viscosity exhibits strong negative correlations with both the diffusion coefficient and conductivity, with mean Pearson correlation coefficients of $-0.998$ and $-0.996$, respectively. In contrast, the diffusion coefficient is strongly positively correlated with conductivity, reaching a mean correlation coefficient of $0.999$. These consistent relationships across all investigated concentrations indicate that the model captures the coupled transport behavior in which reduced viscosity promotes molecular and ionic mobility, leading to enhanced diffusion and conductivity. The concentration-dependent offsets further suggest that TIDE-HMS distinguishes the influence of composition while preserving physically coherent cross-property trends.

 \section{Representation Analysis }
\begin{figure*}[t]
  \centering
  \includegraphics[width=0.8\textwidth]{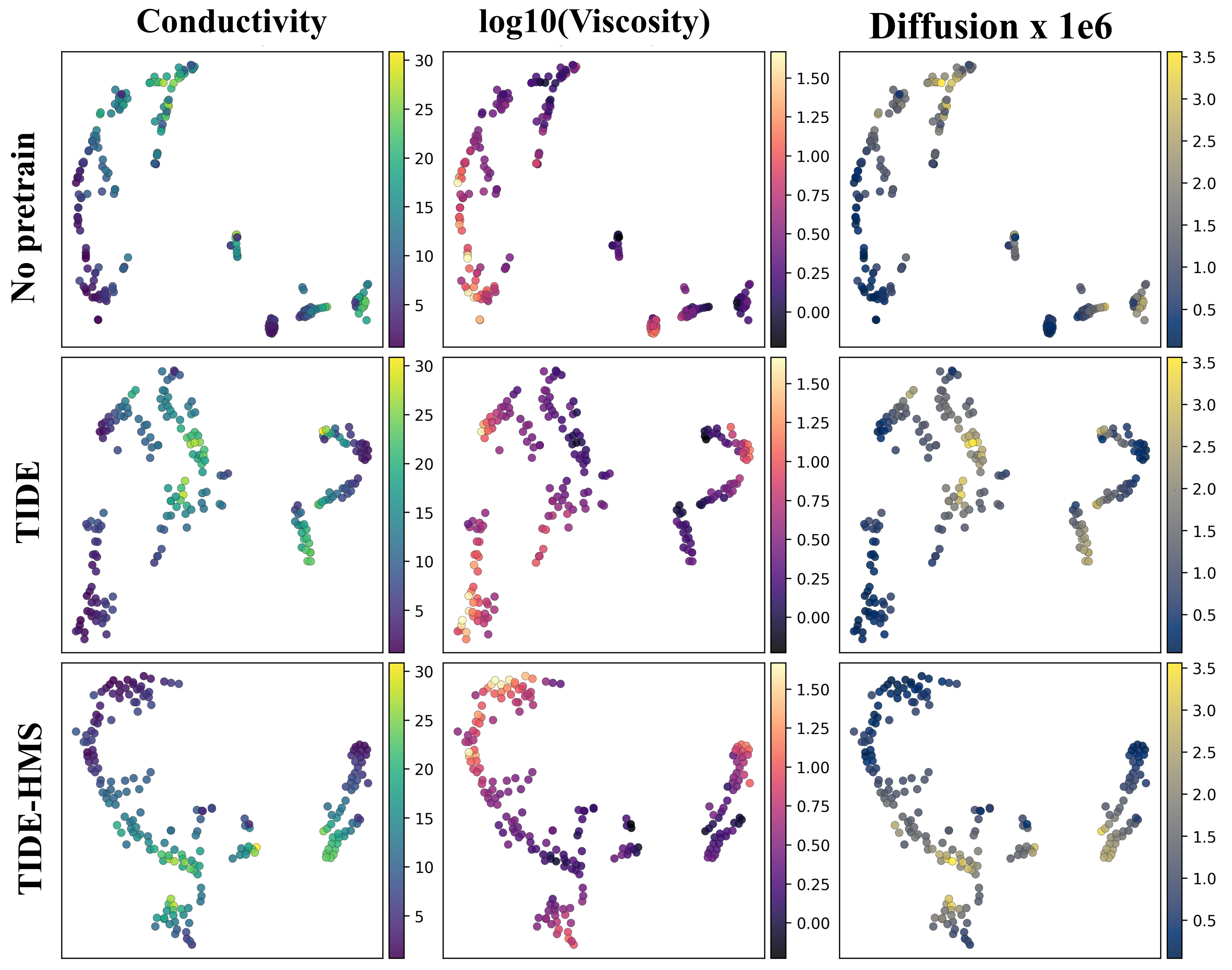}
  \caption{Formula-level t-SNE colored by transport properties.}
  \label{fig:s5}
\end{figure*}

Figure \ref{fig:s5} visualizes the formula-level representations learned by the no-pretraining baseline, TIDE, and TIDE-HMS using t-SNE, with samples colored by conductivity, $\log_{10}$ viscosity, and diffusion coefficient. Without trajectory pretraining, samples with different transport-property values are relatively mixed within several local regions. TIDE produces more coherent property-dependent organization, indicating that trajectory supervision improves the sensitivity of the learned representations to transport behavior. TIDE-HMS exhibits the clearest and smoothest property gradients across the embedding space, with high- and low-value samples more systematically separated. The consistent but opposite color trends of viscosity and those of diffusion and conductivity also reflect the expected coupling among these transport properties. Overall, the visualization suggests that hierarchical multi-scale alignment yields formula representations that are more strongly organized according to transport-related behavior.

\FloatBarrier
\renewcommand{\refname}{Appendix References}

\end{document}